\documentclass[11pt]{article}

\usepackage[letterpaper,margin=1in]{geometry}
\usepackage[T1]{fontenc}
\usepackage{lmodern}
\usepackage{microtype}
\usepackage{graphicx}
\usepackage{amsmath,amssymb}
\usepackage{booktabs}
\usepackage{multirow}
\usepackage{xspace}
\usepackage[dvipsnames]{xcolor}
\usepackage{etoolbox}
\usepackage[numbers,sort&compress]{natbib}
\usepackage[format=plain,labelformat=simple,labelsep=period,font=small]{caption}
\usepackage[font=footnotesize,subrefformat=parens]{subcaption}
\usepackage[hyphens]{url}
\usepackage[shortlabels,inline]{enumitem}
\setlist[itemize]{noitemsep,leftmargin=*,topsep=0.3em}
\setlist[enumerate]{noitemsep,leftmargin=*,topsep=0.3em}
\usepackage[colorlinks,linkcolor=MidnightBlue,citecolor=MidnightBlue,urlcolor=MidnightBlue]{hyperref}
\usepackage[capitalize]{cleveref}

\newcommand{\supp}[1]{the supplementary material}

\title{EgoReal2Sim: Generating Physically Grounded Egocentric Interactions via Self-Improving Agentic Simulation}

\author{
Zhiyi Jiang$^{1,2*}$ \quad
Yang-Yang Li$^{2*}$ \quad
Lin Wang$^{3}$ \quad
Shijian Wang$^{1}$ \\
Zhaolin Chen$^{2}$ \quad
Youyong Kong$^{1}$ \quad
Zongyuan Ge$^{2}$ \quad
Xuelian Cheng$^{2\dagger}$ \\[0.6em]
$^{1}$Southeast University \quad
$^{2}$Monash University \quad
$^{3}$Bosch \\[0.3em]
{\small $^{*}$Equal contribution \quad $^{\dagger}$Corresponding author}
}
\date{}

\begin{document}
\maketitle
\begin{center}
\includegraphics[width=\textwidth]{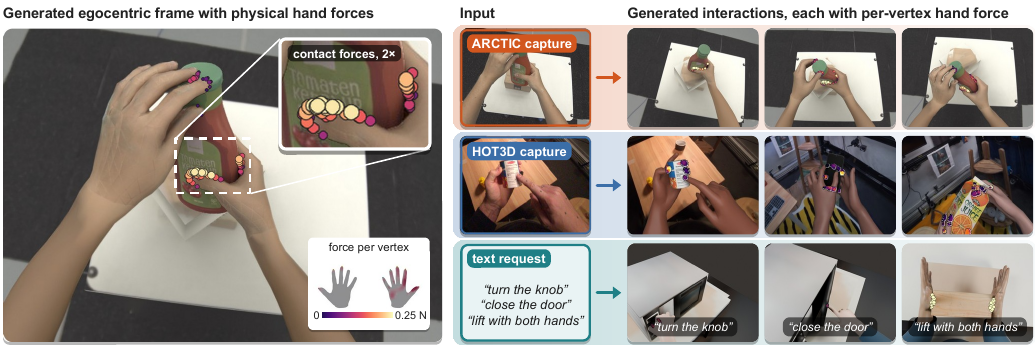}
\captionsetup{hypcap=false}
\captionof{figure}{EgoReal2Sim generates egocentric hand--object data with dense forces from real captures~\cite{arctic,hot3d} and text prompts.
A self-improving agentic framework edits captured interactions and generates new ones in simulation with physics-grounded labels.}
\captionsetup{hypcap=true}
\label{fig:teaser}
\end{center}

\begin{abstract}

We present EgoReal2Sim, a physics-grounded agentic framework that generates egocentric hand--object interactions with force labels from real captures and text prompts. For captured interactions, the framework reconstructs them in simulation and modifies their motions to produce novel variations. For interactions without demonstrations, it generates new motions directly from text prompts. Both pathways share a self-improving loop in which physical and visual checks guide generation, successful solutions are retained as reusable experience, and recurring failures drive revisions to shared simulation tools. To provide force supervision for both captured and simulated interactions, our labelling pipeline combines object dynamics with contact and grip priors tailored to each data source to derive hand force labels at every mesh vertex. The labels satisfy Newton--Euler consistency on 98.4\% of carried frames from an unseen subject and are validated against calibrated pressure measurements. The self-improving loop raises average generation success from 21.1\% to 60.2\%. Finally, compared with training on pressure-pad data alone, adding simulated supervision reduces total hand force estimation error on carried frames by 21.3\%.

\end{abstract}

\section{Introduction}
\label{sec:intro}

Understanding human manipulation from egocentric video requires knowing not only where the hands are and what they touch, but also how much force they exert, which matters for robot learning from human demonstrations.
Egocentric datasets capture natural hand--object geometry and motion~\cite{h2o, arctic}, but these observations do not uniquely determine contact forces because similar-looking interactions can involve different loads.
For example, lifting an empty cup and a full one may look alike yet require different grip strengths.
Learning to infer forces therefore requires force supervision paired with bare-hand images~\cite{egopressure,egophi}.

Obtaining such image--force pairs is difficult because direct force measurement either restricts the interaction or changes the hand's appearance.
Pressure pads provide direct measurements but limit contact to instrumented surfaces~\cite{egopressure}, and tactile gloves allow free manipulation but cover the hand~\cite{opentouch,egotac}. Uninstrumented captures preserve natural appearance and motion but lack force labels~\cite{arctic}.
Recent work bridges this gap by transferring glove measurements to generated bare-hand videos~\cite{touchsight} or by deriving labels from captured geometry with physics~\cite{egophi}.
However, all of these sources remain bounded by the interactions that were actually recorded.
Extending supervision beyond them requires generating novel hand--object interactions whose force labels are consistent with contact geometry and object dynamics.

Simulation can expand interaction coverage by reconstructing captures, editing motions, and generating tasks beyond existing recordings~\cite{robogen}.
However, motions that look plausible may still contain penetration, slipping, or excessive grip, and repairing each interaction by hand limits scale.
Moreover, even a successfully simulated interaction does not determine the forces a human would apply, because many contact force distributions can explain the same motion~\cite{pham2018force}.
A scalable data framework must therefore combine verifiable interaction generation with a force-labelling rule that states its physical assumptions explicitly.

\begin{figure}[t]
\centering
\includegraphics[width=\textwidth]{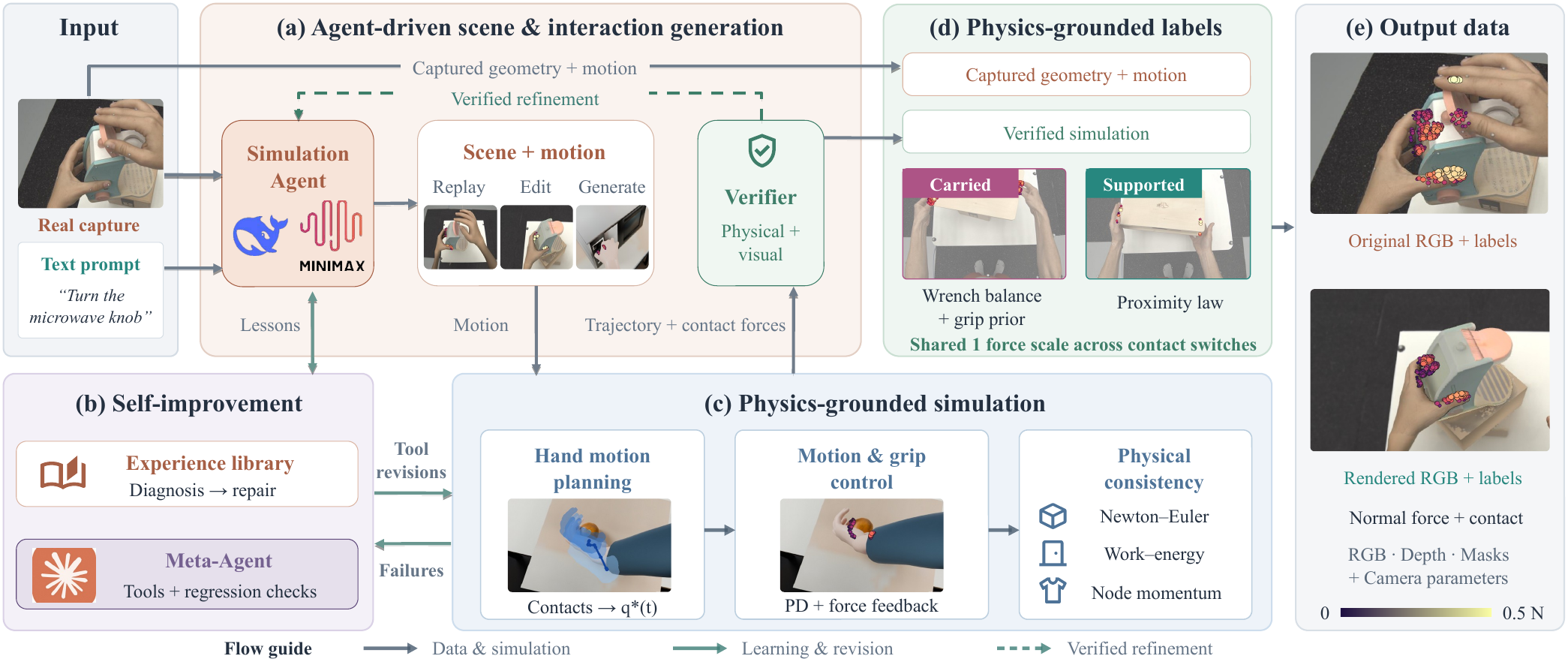}
\caption{EgoReal2Sim labels original images from captured geometry and motion, and expands interactions through agent-driven simulation. (a) The Simulation Agent replays, edits or generates interactions, revising them from Verifier feedback. (b) The Meta-Agent turns recurring failures into lessons and tool revisions. (c) Planning and control produce interactions consistent with object motion. (d--e) Captured and verified simulated records supply labels for original and rendered images.}
\label{fig:overview}
\end{figure}

We introduce EgoReal2Sim, an agentic framework that replaces repeated manual repair with self-improvement in a closed loop (\cref{fig:overview}).
The Simulation Agent either edits captured motions or plans new ones geometrically from text, and then revises motion and control settings using physical and visual diagnostics from an independent Verifier.
Successful repairs are stored as reusable experience, allowing later tasks to draw on prior solutions when the same failures recur.
When those failures originate in shared planners or controllers, a Meta-Agent revises the responsible tools so that subsequent interactions also benefit from the fix.
The Verifier checks each resulting interaction and remains outside agent modification, which keeps data acceptance independent of tool improvement.

We address force ambiguity by separating the net loads constrained by object dynamics from the priors that allocate forces across contacts~\cite{pham2018force}.
For captured carrying motions, a human grip safety margin and contact geometry select an allocation consistent with object dynamics~\cite{westling1984,hiramatsu2015}.
When support conditions or object structure change the load balance, the pipeline selects force models suited to the interaction.
We pair per-vertex MANO~\cite{mano} contact labels and normal forces in newtons with original images or rendered views, bringing force supervision to natural bare-hand footage and interactions beyond the recordings (\cref{fig:teaser}). Our contributions are as follows.

\begin{itemize}
\item We introduce EgoReal2Sim, an agentic framework that unifies real-to-sim reconstruction and generative simulation through closed-loop self-improvement to produce force-labelled egocentric data from real captures and text prompts.
\item We develop a physics-grounded simulation and labelling procedure that combines contact-driven dynamics, object momentum balance, and a human grip prior to provide per-vertex hand forces in newtons across real captures and simulated interactions.
\item We validate force labels through dynamical consistency and agreement with pressure measurements. Replay and generation experiments show that agent self-improvement produces more physically valid interactions, whose resulting supervision improves hand force estimation when labelled grasp captures are scarce or unavailable.
\end{itemize}

\section{Related Work}
\label{sec:related}

\providecommand{\cmark}{\checkmark}
\providecommand{\xmark}{$\times$}
\begin{table}[t]
\centering
\footnotesize
\setlength{\tabcolsep}{3pt}
\caption{Sources of hand-force supervision. \textbf{Biman.}: both hands annotated; \textbf{New}: interactions beyond the recordings.}
\label{tab:related}
\begin{tabular}{@{}lccccccc@{}}
\toprule
\textbf{Data source} & \textbf{Ego} & \textbf{Bare} & \textbf{No sensor} & \textbf{Force} & \textbf{Manip.} & \textbf{Biman.} & \textbf{New} \\
\midrule
EgoPressure~\cite{egopressure}     & \cmark & \cmark & \xmark & \cmark & \xmark & \xmark & \xmark \\
OpenTouch~\cite{opentouch}         & \cmark & \xmark & \xmark & \cmark & \cmark & \xmark & \xmark \\
EgoTac~\cite{egotac}               & \cmark & \xmark & \xmark & \cmark & \cmark & \cmark & \xmark \\
TouchAnything~\cite{touchanything} & \cmark & \xmark & \xmark & \cmark & \cmark & \cmark & \xmark \\
TouchScale~\cite{touchscale}       & \cmark & \xmark & \xmark & \cmark & \cmark & \cmark & \xmark \\
TouchSight~\cite{touchsight}       & \cmark & \cmark & \xmark & \cmark & \cmark & \cmark & \xmark \\
ARCTIC~\cite{arctic}               & \cmark & \cmark & \cmark & \xmark & \cmark & \cmark & \xmark \\
H2O~\cite{h2o}                     & \cmark & \cmark & \cmark & \xmark & \cmark & \cmark & \xmark \\
EgoPHI~\cite{egophi}               & \cmark & \cmark & \cmark & \cmark & \cmark & \cmark & \xmark \\
\midrule
Ours                               & \cmark & \cmark & \cmark & \cmark & \cmark & \cmark & \cmark \\
\bottomrule
\end{tabular}
\end{table}

\paragraph{Egocentric contact and force supervision.}
Vision-based estimators predict hand contact~\cite{haco,densehap}, tactile fields~\cite{egotac,touchanything,ego2contact}, and pressure or force~\cite{egopressure,hope,egophi}.
Their supervision sources differ in measurement access and visual appearance (\cref{tab:related}).
Pressure pads measure planar contact~\cite{pressurevision,pressurevisionpp,egopressure}, while tactile gloves capture object manipulation with gloved-hand imagery~\cite{opentouch,touchscale,egotac,egotactile}.
Bare-hand video synthesis transfers glove measurements~\cite{touchsight,glove2hand}, whereas physics-based annotation pairs labels with original images using captured geometry~\cite{egophi}.
We use captured geometry to label original bare-hand images and complement these recordings with simulated interactions that expand motion and contact coverage.

\paragraph{Egocentric and agentic simulation.}
Interaction reconstruction~\cite{openchoir} and motion synthesis~\cite{howdoido,photohoi,text2hoi,diffh2o,arthoi} provide motion, while Ego2Sim~\cite{ego2sim} and Lucida~\cite{lucida} reconstruct environments.
EgoSim~\cite{egosim} instead generates action-conditioned videos with persistent 3D updates.
For training data, demonstration expansion~\cite{mimicgen,dexmimicgen,demogen,softmimicgen} and task generation~\cite{gensim,gensim2,robogen} increase interaction coverage.
Agents coordinate reconstruction and data production~\cite{agenticreal2sim,agile,agenticrsr,arstag,datafarm,medex,touchtwin}, including scene generation~\cite{sage,embodiedsmith} and environment construction or auditing~\cite{embodiedgenv2,gymanythingrobotics}.
Reusable improvements extend this process through experience~\cite{ace}, prompt optimization~\cite{gepa}, or code revision~\cite{dgm}.
DexFlyWheel~\cite{dexflywheel} and EmbodiRSI~\cite{embodirsi} couple data expansion with policy updates, while DexAgent~\cite{dexagent} retains skills and verifiers for robot trajectory generation.
Our framework retains experience and revises simulation tools to generate force-labelled human-hand interactions, while keeping the Verifier fixed so that tool revisions are evaluated under consistent acceptance rules.

\paragraph{Physics-grounded simulation and force labelling.}
Physics-based methods generate grasps~\cite{dgrasp}, retarget dexterous motion~\cite{maniptrans,dexmachina,omnihoi}, and simulate whole-body~\cite{intermimic,phygenhoi} or deformable interactions~\cite{softgym,daxbench}.
Physical constraints also refine reconstruction~\cite{physicalinteraction,physicsdenoising,dynamichoi} and identify deformable~\cite{phystwin,egophys} or articulated dynamics~\cite{forcetwin}.
Object motion constrains net force and torque but leaves contact-force distributions ambiguous, motivating priors and physical optimization~\cite{pham2015force,pham2018force,li2019motionforces,pact}.
EgoPHI~\cite{egophi} constructs normal-force labels from mesh contact geometry, TouchTwin~\cite{touchtwin} grounds replay in measured touch, and ME-Dex~\cite{medex} records simulated tactile signals along robot trajectories.
Our force labelling combines contact priors with object dynamics used to verify simulations, with independent pressure-pad measurements assessing label scale under planar contact.

\section{Method}
\label{sec:method}

The framework produces physics-grounded interaction data from real captures or text prompts (\cref{fig:overview}), using the input and output representations defined in \cref{sec:method_setup}.
A Simulation Agent edits captured motions or plans new interactions from text prompts, refining them through simulation feedback (\cref{sec:method_harness}).
The \textbf{experience library} and Meta-Agent \textbf{tool revisions} feed these refinements into subsequent generation, forming \emph{closed-loop self-improvement} (\cref{sec:method_improve}).
These tools implement geometric motion planning and force-regulated control, with dynamical consistency checks connecting contact forces to object motion (\cref{sec:method_sim}).
The labelling pipeline then combines object dynamics with contact priors to annotate captured and verified simulated interactions, pairing the labels with original and rendered images, respectively (\cref{sec:method_forcesim}).

\subsection{Task and Data Representation}
\label{sec:method_setup}
Real captures provide egocentric video with MANO~\cite{mano} hand fits, object geometry, and trajectories.
Generative tasks instead start from a text prompt specifying an object and an interaction.
For simulation, we construct scenes in SuperDex~\cite{superdex} with hands, a sim-ready object, a support surface, and a camera.
The assets supply collision geometry and physical properties, including mass, inertia, and contact material parameters, with joint or elastic parameters for articulated or deformable objects. The output pairs images with a normal force in newtons and a binary contact indicator on each of the 778 MANO vertices of a hand (\cref{fig:overview}e).
Auxiliary fields include friction forces, contact pressure, depth, segmentation masks, and camera parameters, with availability recorded by source.

\subsection{Agent-Driven Scene \& Interaction Generation}
\label{sec:method_harness}
Captured motions seed replay and editing, while text prompts require new trajectories within the same refinement loop (\cref{fig:overview}a).

\paragraph{Roles and verification feedback.}
The \emph{Simulation Agent} configures scenes and hand motions with bounded tool parameters, then simulates each proposal within the task budget.
An independent \emph{Verifier} assesses capture agreement or task completion, checking contact validity, load validity, and visibility.
Failed checks return measurements and affected frame ranges to guide motion or control revision.
This cycle of simulation, verification, and revision constitutes verified refinement, after which the Verifier selects frames for export.

\paragraph{Real-frame labelling and interaction editing.}
\label{sec:method_replay}
Original images are labelled from captured geometry and motion, independently of replay success (\cref{sec:method_forcesim}).
To also generate new data from this capture, the agent reconstructs its scene and replays the hand motion, testing whether contact reproduces the observed object motion.
Failed checks guide tracking and grip adjustments, with frames affected by excessive assistance or resets excluded from simulated exports.
\label{sec:method_variants}
The agent then varies motion timing or contact configuration to create edited interactions, each of which is simulated and checked again.
Accepted interactions are rendered with Blender~\cite{blender} and labelled from their simulated geometry and motion.

\paragraph{Generative interactions.}
\label{sec:method_gensim}
For a text prompt, the requested interaction guides asset retrieval or generation and scene construction.
To create the missing motion, the agent selects a motion primitive, a reusable action routine exposed by its tools, and adjusts its mode and bounded parameters to the task.
Each routine includes a geometric planner that adapts the action to the asset and produces a target hand trajectory.
The controller tracks this trajectory with contact-force feedback to realize the planned interaction (\cref{sec:method_sim}).
The resulting measurements guide further agent revisions through the Verifier, and accepted interactions enter the same rendering and labelling process as edited captures.

\subsection{Self-Improvement}
\label{sec:method_improve}
To address recurring physical failures, the Simulation Agent stores diagnoses and successful repairs in an \emph{experience library}, together with supporting runs (\cref{fig:overview}b).
Replay lessons are reviewed before sharing, and a generation lesson must be reproduced on the current asset before guiding further actions.
These lessons guide contact configurations and control settings in subsequent tasks.
The library is frozen during evaluation.

When recurring failures originate in the tools, the \emph{Meta-Agent} uses run traces and physical measurements to revise the responsible planner, controller, or simulation configuration, including its prompting.
For example, persistent slip during palm carrying led to a planner correction that levels the supporting skin surface rather than the joint plane.
Tools are shared after regression checks on development tasks confirm preserved functionality and physical validity.
The revised tools generate subsequent interactions for verification by the Verifier, which neither agent can modify.

\subsection{Physics-Grounded Simulation}
\label{sec:method_sim}
The simulation tools drive object motion through controlled hand contact, returning trajectories and contact measurements for interaction refinement and tool improvement (\cref{fig:overview}c).

\begin{figure}[t]
\centering
\includegraphics[width=\textwidth]{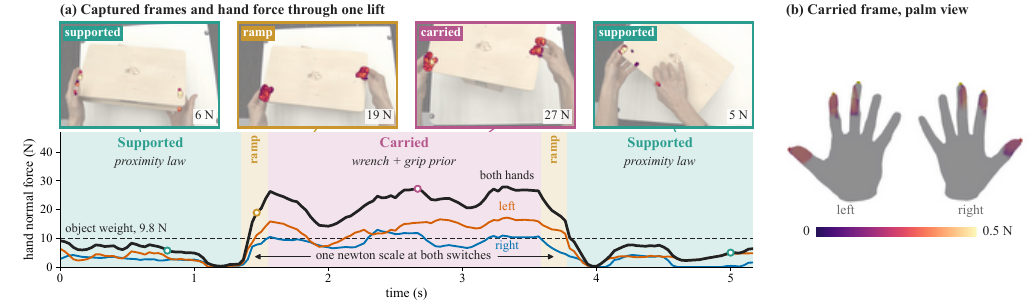}
\caption{Force labels through one captured lift of a 1.0\,kg object. (a) Labelled vertex forces on four frames and the hand totals over time. Supported frames follow the proximity law and carried frames the wrench balance, with one newton scale across both switches. (b) Vertex forces of the carried frame on the flat hands.}
\label{fig:force_labels}
\end{figure}

\paragraph{Hand motion planning.}
The selected primitive's geometric planner adapts contact configurations to the asset without task-specific policy training.
When the action requires a grasp, poses fitted to ARCTIC training subjects~\cite{arctic} are optimized toward surface contact targets, or the fingers close until contact.
Joint limits keep the hand poses anatomically feasible, while clearance and support constraints prevent conflicts with the scene.
The planner connects these contacts across action phases into wrist and finger targets $\mathbf{q}^{\ast}(t)$ at time $t$, respecting articulated joint axes.
Before simulation, the planner checks reachability and scene clearance, returning any violations or visibility failures to the agent for parameter revision.
For replay and editing, captured or transformed motion supplies the target trajectory to the same controller.

\paragraph{Low-level motion and grip control.}
The rotational target $\mathbf{q}_j^\ast(t)$ for joint $j$ is taken from $\mathbf{q}^\ast(t)$.
An implicit PD controller converts pose and velocity errors into joint torques, driving object motion through hand contact.
Normal contact pressure follows a smoothed penalty law, with tangential force bounded by Coulomb friction.
Since friction limits the load a contact can support, feedback regulates force as well as pose.
For replay, applied hand-root wrenches track the balance-based force target in \cref{eq:minforce}.
For generated grips, contact-load feedback adjusts finger closure to a prescribed margin.
For articulated motions, joint-angle feedback adapts the trajectory to resistance.
For joint $j$, the PD law applies the torque
\begin{equation}
\boldsymbol{\tau}_j=k_j(\mathbf{q}^{\ast}_j\ominus\mathbf{q}_j)+\nu_j(\boldsymbol{\omega}^{\ast}_j-\boldsymbol{\omega}_j),
\label{eq:pd}
\end{equation}
where $k_j$ and $\nu_j$ are the stiffness and damping gains, $\boldsymbol{\omega}^{\ast}_j$ and $\boldsymbol{\omega}_j$ the target and simulated angular velocities, and $\ominus$ the rotation-vector error; the wrist translation follows the analogous positional law.
Contact forces follow
\begin{equation}
P=\kappa_{\mathrm{c}}\,\phi(\delta_0-d),\qquad \|\mathbf{f}_{\mathrm{t}}\|\le\mu f_{\mathrm{n}},
\label{eq:penalty}
\end{equation}
where $P$ is the normal contact pressure, $\kappa_{\mathrm{c}}$ the contact stiffness, $d$ the signed surface separation, $\delta_0$ the activation distance, $\phi$ a smoothed positive-part ramp, and $\mathbf{f}_{\mathrm{t}}$ and $f_{\mathrm{n}}$ the tangential force and the normal-force magnitude.

\paragraph{Physical consistency.}
\label{sec:method_gensim_admit}
The Verifier requires simulated contact forces to explain object motion, with the net wrench for a carried rigid object given by
\begin{equation}
\mathbf{F}=m(\mathbf{a}-\mathbf{g}),\qquad
\mathbf{M}=\mathbf{I}\boldsymbol{\alpha}+\boldsymbol{\omega}\times(\mathbf{I}\boldsymbol{\omega}).
\label{eq:wrench}
\end{equation}
Here $\mathbf{F}$ and $\mathbf{M}$ denote net contact force and torque about the object's center of mass.
Mass $m$, inertia tensor $\mathbf{I}$ about that center, center-of-mass acceleration $\mathbf{a}$, gravitational acceleration $\mathbf{g}$, angular velocity $\boldsymbol{\omega}$, and angular acceleration $\boldsymbol{\alpha}$ describe the object, with vector and tensor quantities expressed in world coordinates.
For free articulated objects, we use an equivalent-rigid-body approximation at the current joint configuration, with inertia assembled from the parts and angular motion taken from the base part.
For fixed-base articulated parts, we check the work--energy ratio
\begin{equation}
\psi=\frac{W_{\mathrm{hand}}}{\Delta E_{\mathrm{kin}}+\Delta E_{\mathrm{pot}}+W_{\mathrm{drag}}}\approx1,
\label{eq:energy}
\end{equation}
where $\psi$ is the dimensionless ratio of hand-contact work $W_{\mathrm{hand}}$ to kinetic and gravitational potential energy changes $\Delta E_{\mathrm{kin}},\Delta E_{\mathrm{pot}}$ plus joint-friction dissipation $W_{\mathrm{drag}}$, all over the same interval.
For cloth nodes $i$, momentum balance requires
\begin{equation}
\mathbf{F}_{\mathrm{hand}}+\mathbf{F}_{\mathrm{support}}
=\textstyle\sum_i m_i(\mathbf{a}_i-\mathbf{g}),
\label{eq:deform}
\end{equation}
where $\mathbf{F}_{\mathrm{hand}}$ and $\mathbf{F}_{\mathrm{support}}$ sum world-frame forces exerted on the cloth by hands and supports, and $m_i,\mathbf{a}_i$ are node mass and acceleration.
The wrench in \cref{eq:wrench} also supplies the net load constraint for the corresponding force labels.

\subsection{Physics-Grounded Labels}
\label{sec:method_forcesim}
Force labelling uses captured or simulated hand and object meshes, object poses and mass, and the support surface (\cref{fig:overview}d).
Object dynamics constrains net contact force and torque, while support conditions determine how the hands and the environment share the load.
The remaining internal squeeze and spatial distribution require contact priors~\cite{pham2018force}, which we first describe for captured interactions before specifying their use in simulation.

\paragraph{Carried objects.}
When the hands carry the object, they must supply the wrench of \cref{eq:wrench}, which multiple grips can balance.
To encode a human grip safety margin~\cite{westling1984,goodwin1998,hiramatsu2015}, we reduce friction coefficient $\mu$ by a factor $\gamma>1$ and minimize total normal force $\Lambda$,
\begin{equation}
\begin{aligned}
\Lambda={}&\min_{\boldsymbol{\beta}\ge0}\sum_{c,r}\beta_{cr}\quad\text{s.t.}\quad\sum_c\mathbf{f}_c=\mathbf{F},\\
&\sum_c(\mathbf{p}_c-\mathbf{x})\times\mathbf{f}_c=\mathbf{M}.
\end{aligned}
\label{eq:minforce}
\end{equation}
Here $\boldsymbol{\beta}$ collects nonnegative force weights $\beta_{cr}$ for friction-pyramid edge $r$ at contact $c$, giving $\mathbf{f}_c=\sum_r\beta_{cr}(\mathbf{n}_c+\frac{\mu}{\gamma}\mathbf{u}_{cr})$.
The inward normal $\mathbf{n}_c$ and tangent directions $\mathbf{u}_{cr}$ are unit vectors.
Contact force $\mathbf{f}_c$ acts on the object at $\mathbf{p}_c$, and $\mathbf{x}$ is its center of mass, all in world coordinates.
The total $\Lambda$ scales a geometric allocation prior: with $d_i$ the distance of hand vertex $i$ to the object surface and $\sigma_i$ its skin area, contact $c$ receives the fraction $\pi_c$ of the weights $\sigma_i\max(0,b'-d_i)^2$ ($b'=2$\,mm) of its vertices.
Normal and tangential forces are then solved jointly,
\begin{equation}
\min_{\boldsymbol{\beta}\ge0}\sum_{c}\bigl(\lambda_c(\boldsymbol{\beta})-\Lambda\pi_c\bigr)^2+\epsilon\sum_{c}\|\mathbf{f}_{\mathrm{t},c}(\boldsymbol{\beta})\|^2+w^2\bigl\|\mathbf{A}\boldsymbol{\beta}-[\mathbf{F};\mathbf{M}]\bigr\|^2,
\label{eq:projection}
\end{equation}
where $\lambda_c$ and $\mathbf{f}_{\mathrm{t},c}$ are the normal and tangential forces at contact $c$, $\mathbf{A}$ maps edge forces to the net force and torque, $\epsilon=10^{-2}$ favors small tangential forces, and $w=10^4$ enforces wrench balance.
We use $\mu=0.5$ and $\gamma=1.667$ and solve with non-negative least squares~\cite{lawson1974}.
Mapping these forces to nearby vertices produces the dense labels.

\paragraph{Supported objects.}
For supported objects, an area-weighted proximity law estimates hand pressure not determined by motion~\cite{sofa,egophi}.
For hand $h$, the total normal force is
\begin{equation}
F_h=\sum_i s\,\sigma_i\max(0,b-d_i),
\label{eq:band}
\end{equation}
with contact band $b=5$\,mm and stiffness $s$.
Lift-off and set-down transfer the mass- and motion-based scale of the carried frames to this law as load shifts between surface and hands (\cref{fig:force_labels}):
\begin{equation}
s=\operatorname*{median}_{e\in\mathcal{E}}\frac{\sum_{t\in\mathcal{T}^{\mathrm{car}}_e}\Lambda_t}{\sum_{t\in\mathcal{T}^{\mathrm{sup}}_e}\sum_h\bar F_{h,t}},
\label{eq:scale}
\end{equation}
where $\mathcal{E}$ are the lift-off and set-down events, $\mathcal{T}^{\mathrm{car}}_e$ and $\mathcal{T}^{\mathrm{sup}}_e$ the five carried and five supported frames next to event $e$, and $\bar F_{h,t}$ the proximity force at unit stiffness.
A linear ramp over at most 0.5\,s before lift-off, and a corresponding release at set-down, models gradual load transfer.
The narrower kernel
\begin{equation}
f_i=F_h\frac{\sigma_i\max(0,b'-d_i)^2}{\sum_j\sigma_j\max(0,b'-d_j)^2}
\label{eq:shape}
\end{equation}
distributes each total across nearby vertices without changing it.

\paragraph{Simulated records and validity.}
Force labels use object-specific models and available measurements. Rigid episodes use full-friction wrench allocation and proximity labels on supported frames. Fixed-base articulated parts use proximity labels only when simulated contacts pass the work--energy check, while cloth uses solver-reported normal forces validated against node momentum balance. Frames failing force checks retain contact labels but have force supervision masked, with field provenance and availability recorded. Labels are paired with original or rendered images in a shared MANO representation.
Generated rigid episodes solve the carried force with the full friction coefficient and without the tangential penalty, and their supported frames use \cref{eq:band} at the global stiffness without the kernel of \cref{eq:shape}.

\section{Experiments}
\label{sec:experiments}
\newcommand{\up}[1]{\textbf{#1}}
\newcommand{\dg}[1]{{\scriptsize\color[HTML]{2E8A57}#1}}
\newcommand{\dn}[1]{{\scriptsize\color{gray}#1}}

EgoReal2Sim aims to generate physically grounded force labels for egocentric hand--object data at scale through self-improving agents, and to improve force estimation when labelled grasp captures are scarce. Our evaluation addresses four questions. \textbf{Q1 (\cref{sec:exp_force_validation}):}  Are the generated force labels physically consistent and accurate against measured forces?  \textbf{Q2 (\cref{sec:exp_r2s_data,sec:exp_gensim}) :}  Do the real-to-sim and generative simulation pathways produce more physically valid data than search, including previously unseen interactions?   \textbf{Q3 (\cref{sec:exp_ablation}):} Which components of the self-improving framework contribute to these gains?  \textbf{Q4 (\cref{sec:exp_training}):} Does the generated data improve hand force estimation when labelled grasp captures are scarce? 

\begin{figure}[t]
\centering
\includegraphics[width=0.62\textwidth]{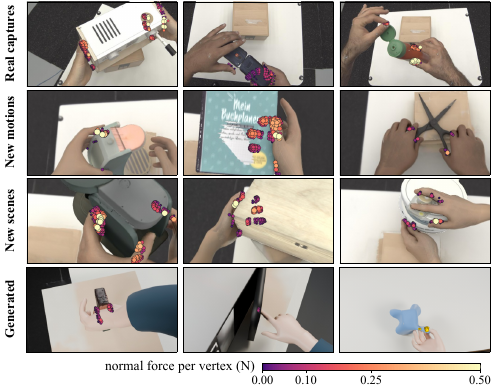}
\caption{Data with force labels. From the top, the rows show real ARCTIC captures, real-to-sim replays with edited motions, replays in new scenes, and generative episodes without a capture. }
\label{fig:qual_data}
\end{figure}

\subsection{Experimental Setup}
\label{sec:eval_protocol}

\paragraph{Datasets.}

We evaluate on held-out subjects from three egocentric datasets, with no overlap with training, model selection, or framework development. ARCTIC~\cite{arctic} subject s05 tests bimanual manipulation of articulated objects, while H2O~\cite{h2o} subject 4 tests cross-dataset generalization. EgoPressure~\cite{egopressure} participants p\_016--p\_021 provide calibrated pressure-pad measurements for evaluating force estimates. To complement these real datasets, EgoReal2Sim generates 1{,}154 simulated episodes, comprising 1{,}088 replays of ARCTIC training captures and 66 episodes generated without captured demonstrations. Our labelling pipeline also annotates all 267 real ARCTIC training sequences as shown in \cref{fig:qual_data}. Each frame carries per-vertex contact labels on the MANO hand, with normal-force labels in newtons that pass the force-validity check.

\subsection{Validation of the Force Labels}
\label{sec:exp_force_validation}

\begin{figure}[t]
\centering
\includegraphics[width=0.62\textwidth]{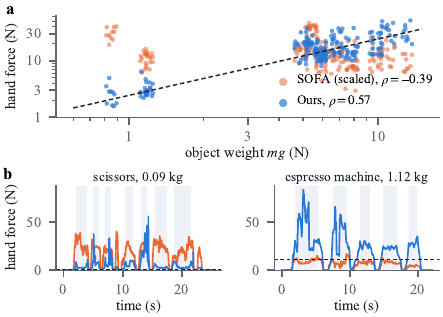}
\caption{Hand force on carried ARCTIC frames, ours against SOFA. (a) Median force per sequence against object weight. (b) Force over time for a light and a heavy object, with carried frames shaded and the weight dashed.}
\label{fig:sofa_carried}
\end{figure}

Our physics-grounded labels establish a Newton scale through three steps: mass–gravity anchoring, support-transition transfer, and contact-geometry-based labeling. We validate each step against physical consistency or an external reference. Mass--gravity anchoring: Across 267 training sequences, captured contacts balance the Newton--Euler wrench within their friction cones in 99.4\% of carried frames, with a median grip of $2.51\times$ object weight, within the human-grip range~\cite{westling1984}. Support-transition transfer: Hand force changes little at lift-off and set-down, supporting continuous force-scale transfer. Contact-geometry-based labeling: On supported frames, our per-frame hand-force totals correlate with those of EgoPHI~\cite{egophi} (median Pearson \(r=0.86\) over 340 hand tracks), which uses SOFA~\cite{sofa} penalty springs validated against a physical plate. As shown in \cref{fig:sofa_carried}, our force scales with object weight after lift-off, consistent with human grip, whereas SOFA's geometry-driven force fails to track load.

\begin{figure}[t]
\centering
\includegraphics{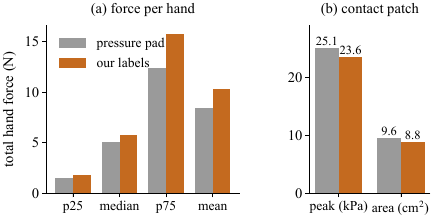}
\caption{Our labels against a calibrated pressure pad on EgoPressure participants p\_011--p\_015, on which no parameter of the label rule is fitted.}
\label{fig:pad}
\end{figure}

These checks test each step against its neighbour, so the absolute scale needs a force measured outside the rule~\cite{pham2018force}.
We apply the rule, with the stiffness from the ARCTIC training subjects, to the captured hands of EgoPressure participants p\_011--p\_015, whose pad measurements never enter the rule.
The labels match the pad in total force and in peak pressure inside the contact patch (median $5.71$ against $5.06$\,N, \cref{fig:pad}).
The simulated frames inherit the same scale, since SuperDex carries real objects with a net hand force of $0.987$ times the load $m(\mathbf{a}-\mathbf{g})$ of their motion.
Captured labels, simulated labels ,and pad measurements thus share one unit and can supervise one force output.

\subsection{Agentic Real-to-Sim Generation}
\label{sec:exp_r2s_data}
\label{sec:exp_harness}
\label{sec:exp_r2s_harness}

With valid labels, the value of agentic real-to-sim generation is the share of a capture that becomes physically valid data.
We compare the Simulation Agent with default settings, random search and coordinate search on twelve ARCTIC training sequences that were not used to develop the framework, with the same budget of twelve replays.
A frame is kept when the simulation follows the capture and passes every check.
A squeeze is a simulated frame on which one hand presses with more than ten times the object's weight, a physically implausible grip.
The Simulation Agent's replays keep the most frames with the fewest squeezes, and they lead every baseline on every sequence (\cref{tab:ablation}).
They keep $40.4\%$ of the frames against at most $25.7\%$ for search, at a cost of \$0.05 per sequence.

Agentic editing expands each capture into novel interactions by changing motion, contact geometry, and hand load. We define contact states as object-frame bins of object part, surface patch, and hand region with force present in at least three kept frames. Of 534 Simulation-Agent-selected slowed, hinge-scaled, or grasp-shifted variants, $93\%$ reach previously unseen states. Together, these variants increase contact coverage by $29\%$, making the generated data more diverse than the source captures.

\subsection{Agentic Generative Simulation}
\label{sec:exp_gensim}

Without a capture, the framework must generate episodes from text prompts with forces that balance object motion. We evaluate this route on 18 held-out rigid, articulated and deformable assets across four interaction types (\cref{tab:gensim}). An asset is solved when its episode passes all checks within the task budget. Following EmbodiedSmith~\cite{embodiedsmith}, we replay each solved asset's frozen request, scene and plan on ten held-out placements to test reproducibility. The average success rate (ASR) measures the average fraction of successful placements across all assets, counting unsolved assets as zero. We compare Base, with an empty experience library, against Self-improved, which adds experience from training assets and Meta-Agent tool revisions.

Self-improvement nearly triples the ASR, from $21.1\%$ to $60.2\%$, and raises it on every interaction type.
With it, the Simulation Agent solves 12 instead of 5 assets.
The admitted episodes are also reliable and physically consistent.
A frozen plan succeeds on most unseen placements, while contact forces track motion-induced loads in rigid and articulated objects and the summed momentum change of a cloth sheet (\cref{eq:deform}).
The self-improving framework thus produces physically valid interactions from text alone.

\begin{table}[t]
\centering
\caption{Generative simulation on 18 held-out assets, with the better version in bold and metrics as in \cref{sec:exp_gensim}.}
\label{tab:gensim}
\small
\setlength{\tabcolsep}{4pt}
\begin{tabular}{@{}lc cc c c@{}}
\toprule
&  & \multicolumn{2}{c}{\textbf{ASR (\%)$\uparrow$}} & \textbf{Frozen plan} & \\
\cmidrule(lr){3-4}
\textbf{Interaction} & \textbf{Assets} & \textbf{Base} & \textbf{Self-improved} & \textbf{success (\%)} & \textbf{Balance} \\
\midrule
Lift and carry (rigid) & 9 & 22.2 & \textbf{75.6} & 97.1 & 1.00 \\
Rotate (cap, knob) & 3 & 33.3 & \textbf{60.0} & 90.0 & 0.97 \\
Open\,/\,close (hinge) & 3 & 26.7 & \textbf{30.0} & 90.0 & 1.01 \\
Lift (cloth) & 3 & 0.0 & \textbf{44.4} & 66.7 & 1.00 \\
\midrule
All & 18 & 21.1 & \textbf{60.2} & 90.3 & \\
\bottomrule
\end{tabular}
\end{table}

\begin{table}[t]
\centering
\caption{Three-test-set comparison (WiLoR hands, best validation checkpoint, one seed). All methods are fine-tuned in the same setting on real training data (Real); HACO with its force head is also fine-tuned with simulated data ($\mathcal{S}$).  Bold: best per column.}
\label{tab:main}
\resizebox{\textwidth}{!}{%
\begin{tabular}{l l ccc cc ccc}
\toprule
&  & \multicolumn{3}{c}{\textbf{ARCTIC s05}} & \multicolumn{2}{c}{\textbf{H2O}} & \multicolumn{3}{c}{\textbf{EgoPressure}} \\
\cmidrule(lr){3-5}\cmidrule(lr){6-7}\cmidrule(lr){8-10}
\textbf{Method} & \textbf{Data} & \textbf{Frame F1$\uparrow$} & \textbf{Vertex F1$\uparrow$} & \textbf{MAE$\downarrow$} & \textbf{Frame F1$\uparrow$} & \textbf{Vertex F1$\uparrow$} & \textbf{Frame F1$\uparrow$} & \textbf{Vertex F1$\uparrow$} & \textbf{MAE$\downarrow$} \\
\midrule
PressureVision++~\cite{pressurevisionpp} & Real & 0.760 & 0.235 & 64.7 & 0.693 & 0.151 & 0.730 & 0.084 & 100.5 \\
PressureVision~\cite{pressurevision} & Real & 0.768 & 0.225 & 64.8 & 0.598 & 0.116 & 0.740 & 0.080 & 100.6 \\
HACO~\cite{haco} & Real & 0.864 & 0.565 & 56.8 & 0.689 & \textbf{0.426} & 0.759 & 0.673 & 89.3 \\
HACO~\cite{haco} & Real + $\mathcal{S}$ & \textbf{0.935} & \textbf{0.580} & \textbf{56.3} & \textbf{0.814} & 0.415 & \textbf{0.894} & \textbf{0.712} & \textbf{88.3} \\
\bottomrule
\end{tabular}}
\end{table}

\subsection{Ablation Studies}
\label{sec:exp_ablation}

The framework improves at three complementary levels: within individual tasks, across tasks, and through shared tools. Verifier feedback identifies failures during a run, allowing the agent to repair the current task. The experience library carries successful solutions across tasks, giving each new asset a stronger starting point. Tool revisions update shared planning and control components, addressing recurring failures at their source. \Cref{tab:ablation} evaluates the contribution of each component by adding or removing one at a time, using the twelve replay sequences from \cref{sec:exp_r2s_data} and the 18 held-out assets from \cref{sec:exp_gensim}.

\begin{table}[t]
\centering
\caption{Ablation of the framework. (a) Replay of twelve ARCTIC sequences with twelve replays each. Refinement without the agent uses coordinate search. (b) Generation on 18 held-out assets. $\checkmark$ and $\times$ indicate enabled and disabled components, respectively.}
\label{tab:ablation}
\small
\setlength{\tabcolsep}{3pt}
\begin{tabular}{@{}ccc cc@{}}
\toprule
\multicolumn{5}{@{}l}{(a) Real-to-sim replay} \\
\midrule
Refinement & Agent & Failure ranges & Kept (\%)$\uparrow$ & Squeeze (\%)$\downarrow$ \\
\midrule
$\times$ &$\times$  &$\times$  & 23.1 & 13.3 \\
$\checkmark$ &$\times$  &$\times$  & 25.7 & 12.7 \\
$\checkmark$ & $\checkmark$ &$\times$  & 37.7 & 11.1 \\
$\checkmark$ & $\checkmark$ & $\checkmark$ & \textbf{40.4} & \textbf{3.8} \\
\midrule
\multicolumn{5}{@{}l}{(b) Generation} \\
\midrule
Agent & Experience library & Tool revisions & Solved$\uparrow$ & ASR (\%)$\uparrow$ \\
\midrule
$\checkmark$ &$\times$  &$\times$  & 5 & 21.1 \\
$\checkmark$ & $\checkmark$ &$\times$  & 7 & 32.4 \\
$\checkmark$ & $\checkmark$ & $\checkmark$ & \textbf{12} & \textbf{60.2} \\
\bottomrule
\end{tabular}
\end{table}

Verifier feedback localizes failing frame ranges, keeping refinements physically plausible. Without this feedback, the share of squeeze frames rises from $3.8\%$ to $11.1\%$. Search over the same settings and budget retains far fewer frames, showing that effective feedback requires an agent to interpret and act on it. Across tasks, the experience library transfers successful solutions to new assets, raising ASR from $21.1\%$ to $32.4\%$ over the Base framework. Gains are concentrated in rotation, hinges and cloth, where both versions use identical tools. For example, an opposed pinch learned for one cap transfers to new caps, while two cloth assets are solved only with the library.

Tool revisions address recurring failures at their source. Meta-Agent revisions passing development-task regression checks raise ASR to $60.2\%$, solving at least seven of nine rigid assets with either library. A revised planner solves a held-out hinged asset by targeting its lid's free edge. Shared replay tools raise lift-frame retention from $17\%$ to $41\%$ through grip control and preserve force labels through segment-wise derivatives between resets.

\subsection{What the Data Teach an Estimator}
\label{sec:exp_training}

Our data are useful if they improve hand force estimation where labelled real data are missing, so we fine-tune one estimator on different training sets and compare what each set teaches it.

We test whether EgoReal2Sim improves hand force estimation when real force labels are scarce. We fine-tune HACO~\cite{haco}, a dense hand-contact estimator, with an additional head predicting per-vertex normal forces in newtons. All models start from released checkpoints and are fine-tuned on WiLoR~\cite{wilor} hand crops from the eight ARCTIC training subjects and EgoPressure participants p\_001--p\_015, with checkpoints selected on held-out sequences of these subjects. The force head predicts $f_v=\sigma(\ell_v)\,s_{\mathrm{N}}\,\mathrm{softplus}(z_v)$ from HACO's contact probability $\sigma(\ell_v)$ and a fixed scale $s_{\mathrm{N}}=0.355$\,N, and adds a smooth-$\ell_1$ loss on $f_v/s_{\mathrm{N}}$ to HACO's contact loss. We evaluate contact using frame and vertex F1, and force using MAE over ground-truth contact vertices and total hand-force error on carried frames. Compared with PressureVision~\cite{pressurevision} and PressureVision++~\cite{pressurevisionpp}, HACO achieves substantially better contact localization and lower force error. Adding our simulated data $\mathcal{S}$ further improves contact and force estimation on ARCTIC and EgoPressure, while maintaining comparable contact performance on H2O (\cref{tab:main}). With little or no labelled real data, the simulated data give larger gains (\cref{tab:r2s_data}).

\begin{table}[t]
\centering
\caption{Simulated data added to pad-only and 10\%-real training (three seeds), in bold where the 95\% CI of the change excludes zero. The 10\% real set holds one ARCTIC training subject and two EgoPressure participants; simulated frames make up 27\% of every epoch (42\% with pad data alone). Held is the share (\%) of carried H2O frames whose predicted total force reaches the object's weight, MAE is over ground-truth contact vertices in mN, and the carried error is the total-hand-force error on carried ARCTIC frames in N.}
\label{tab:r2s_data}
\small
\setlength{\tabcolsep}{3pt}
\resizebox{\textwidth}{!}{%
\begin{tabular}{@{}l cc cc c cc@{}}
\toprule
 & \multicolumn{2}{c}{\textbf{H2O}} & \multicolumn{2}{c}{\textbf{ARCTIC}} & \textbf{Carried} & \multicolumn{2}{c}{\textbf{EgoPressure}} \\
\cmidrule(lr){2-3}\cmidrule(lr){4-5}\cmidrule(lr){6-6}\cmidrule(lr){7-8}
\textbf{Real training data} & \textbf{F1$\uparrow$} & \textbf{Held$\uparrow$} & \textbf{F1$\uparrow$} & \textbf{MAE$\downarrow$} & \textbf{err.\,(N)$\downarrow$} & \textbf{F1$\uparrow$} & \textbf{MAE$\downarrow$} \\
\midrule
Pad only & 0.173 & 14.9 & 0.243 & 65.8 & 10.75 & 0.708 & 86.8 \\
\quad + sim. & \up{0.406} \dg{+0.233} & \up{65.2} \dg{+50.3} & \up{0.510} \dg{+0.267} & \up{59.4} \dg{$-$6.4} & \up{8.46} \dg{$-$2.29} & 0.710 \dn{+0.002} & \up{84.4} \dg{$-$2.4} \\
\midrule
10\% & 0.401 & 64.5 & 0.541 & 58.2 & 7.60 & 0.625 & 94.4 \\
\quad + sim. & \up{0.421} \dg{+0.020} & \up{67.3} \dg{+2.8} & \up{0.550} \dg{+0.009} & 57.6 \dn{$-$0.6} & \up{7.38} \dg{$-$0.22} & \up{0.639} \dg{+0.014} & \up{92.0} \dg{$-$2.4} \\
\bottomrule
\end{tabular}}
\end{table}

\begin{figure}[t]
\centering
\includegraphics{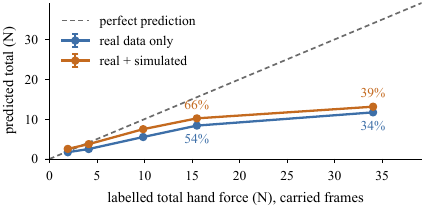}
\caption{Predicted against labelled total hand force on carried frames of held-out ARCTIC sequences, in label quintiles with 95\% intervals. Both estimators use all real data, and percentages give the recovered share of the heaviest loads.}
\label{fig:pred_curve}
\end{figure}

Even with all real training data, simulated supervision further improves load estimation. Since real captures contain few heavy loads, real-only training tends to underestimate force on heavy objects. Simulated interactions provide additional carried frames with forces grounded in object weight and motion, reducing total hand-force error from $7.36$ to $6.97$\,N.  The improvement is greatest for heavy loads, where the estimator recovers 66\% rather than 54\% of a 15 N load (\cref{fig:pred_curve}). Median predictions remain within the label range, indicating improved load calibration rather than uniform force inflation. Thus, real data teach the estimator where contact occurs, while simulated data teach how much force the interaction requires.

\section{Conclusion}
\label{sec:conclusion}
We presented EgoReal2Sim, a self-improving framework that generates force-labelled egocentric interactions from captures and text prompts. Its labels are dynamically consistent and validated against pressure measurements, while generated data improve contact and force estimation on real images, including carried-object load prediction. EgoReal2Sim thus provides the physical supervision missing from egocentric video.
\paragraph{Limitations.}
Grip forces above the minimum holding threshold rely on a human grip margin rather than direct measurements. Pressure-pad validation measures total force but not within-grasp force distribution. Asset masses come from measurements, specifications, or estimates informed by material priors.

\bibliographystyle{plainnat}
\bibliography{refs}

\end{document}